\documentclass{article}
\usepackage{iclr2026_conference,times}

\usepackage{amsmath,amsfonts,bm}

\def\eqref#1{equation~\ref{#1}}

\def\1{\bm{1}}

\DeclareMathAlphabet{\mathsfit}{\encodingdefault}{\sfdefault}{m}{sl}
\SetMathAlphabet{\mathsfit}{bold}{\encodingdefault}{\sfdefault}{bx}{n}

\usepackage{graphicx,booktabs,placeins,etoolbox,multirow}
\usepackage{iftex}      
\usepackage{makecell}
\usepackage{float}                 
\usepackage{flafter}               
\usepackage{tabularx}
\usepackage{array}
\usepackage{booktabs}
\usepackage{diagbox}
\ifXeTeX
  \usepackage{fontspec}
\fi
\usepackage[unicode,hidelinks]{hyperref}
\usepackage{url}
\graphicspath{{figures/}}
\hypersetup{pdftitle={PEN-EVAL: A Pen-Trajectory Reasoning Benchmark for Multimodal Agents},
  pdfauthor={Your Name},bookmarksnumbered=true}

\newif\ifpenDraft
\penDrafttrue
\ifpenDraft
  \makeatletter
  \patchcmd{\@maketitle}{Under review as a conference paper at ICLR 2026}{PEN-EVAL\quad Working paper}{}{}
  \patchcmd{\@maketitle}{Published as a conference paper at ICLR 2026}{PEN-EVAL\quad Working paper}{}{}
  \patchcmd{\@maketitle}{Paper under double-blind review}{\relax}{}{}
  \makeatother
\fi
\iclrfinalcopy   
\title{PEN-EVAL: A Pen-Trajectory Reasoning\\Benchmark for Multimodal Agents}
\author{%
  Shiwei Chen, Fangfang Lu, Dandan Zhu, Kaiwei Zhang
}
\newcommand{\ToLower}[1]{\operatorname{lower}\!\left(#1\right)}
\newcommand{\Ind}{\mathbb{I}}
\renewcommand{\arraystretch}{1.16}
\begin{document}
\maketitle

\begin{abstract}
Can a multimodal agent read a handwritten word when neither the pen tip nor the writing is visible? To answer this question, we introduce PEN-EVAL, a benchmark in which agents infer English words from videos showing only the upper part of a pen and part of the writer's hand. The benchmark comprises 100 recordings of words ranging from 2 to 15 letters and spanning three capitalization patterns. Of the five models we evaluated as agents, only GPT-6.3 Astra recovered any complete words. In a paired evaluation with the clips in shuffled order, it reproduced both spelling and capitalization for 84\% of words in the audio condition and 93\% in the silent condition. Intermediate outputs show that the agent tracked the position and angle of the pen barrel to estimate the motion of the hidden tip. It then used stroke geometry, letter shapes, and English spelling patterns to infer the word. PEN-EVAL offers a way to study how multimodal agents reason about motion when key parts of an action are out of view.
\end{abstract}


\section{Introduction}\label{sec:intro}
Understanding visual dynamics involves not only recognizing directly observable content but also inferring hidden information from indirect motion cues. Although recent multimodal large language models (MLLMs) have demonstrated remarkable capabilities in video understanding~\cite{fu2025video,Gao_2026_CVPR}, temporal perception~\cite{liu2024tempcompass,zhang2025mesh}, and fine-grained motion comprehension~\cite{hong2025motionbench}, their ability to infer the outcomes of partially observed actions remains insufficiently understood~\cite{AIBench,zhang2025large,zhang2025sycophancy,yang2026trapped}. Handwriting provides a compelling scenario for investigating this capability. Conventional handwriting recognition relies on visible ink traces or directly observed pen-tip trajectories~\cite{plamondon2000online,munich2002visual}. However, even when both the pen tip and the written content are entirely occluded, the motion of the visible pen barrel may still encode rich information about the underlying writing process. This raises a fundamental question: \textit{Can multimodal agents recover handwritten content solely from the indirect motion cues of a pen barrel?}

Previous studies demonstrate that handwriting can be inferred from indirect signals. Early approaches like WritingHacker~\cite{yu2016WritingHacker} and Pentelligence~\cite{schrapel2018pentelligence} exploit acoustic and motion data for digit recognition, while HW-Spy~\cite{hwspy} reconstructs handwriting from pen-tail movements. Recently, general-purpose MLLMs have begun to explore this domain. For instance, The Unwritten Benchmark~\cite{unwritten} investigates word inference without visible ink, but is limited to simple 2--5 letter lowercase words. Similarly, while MotionLeak~\cite{wu2026motionleak} demonstrates that MLLMs can recover concealed written content from indirect motion cues, it primarily focuses on message-level privacy auditing. Consequently, the ability of general agents to perform controlled word-level evaluations across diverse lengths, complex capitalization patterns, and matched audio conditions remains insufficiently explored.

\begin{table}[!t]
\centering\small
\caption{Distribution of word lengths in PEN-EVAL.}\label{tab:length}
\begin{tabular*}{0.89\linewidth}{@{\extracolsep{\fill}}*{15}{c}@{}}
\toprule
Letters per word & 2 & 3 & 4 & 5 & 6 & 7 & 8 & 9 & 10 & 11 & 12 & 13 & 14 & 15 \\
\midrule
Words & 5 & 21 & 9 & 17 & 5 & 1 & 5 & 6 & 5 & 4 & 3 & 10 & 6 & 3 \\
\bottomrule
\end{tabular*}
\vspace{-10pt}
\par\medskip
\caption{Capitalization patterns in the reference transcriptions.}\label{tab:caps}
\begin{tabular*}{.89\linewidth}{@{\extracolsep{\fill}}cccc@{}}
\toprule
Pattern & Lowercase & Initial capital & Uppercase \\
\midrule
Words & 47 & 15 & 38 \\
Proportion & 47.0\% & 15.0\% & 38.0\% \\
\bottomrule
\end{tabular*}
\vspace{-10pt}
\end{table}

To bridge this gap, we introduce PEN-EVAL, a benchmark specifically designed to evaluate pen-barrel trajectory reasoning capabilities. The benchmark comprises 100 continuous recordings of English words, with lengths ranging from 2 to 15 letters, covering three capitalization patterns and totaling 714 letters. Each recording is paired with an identical silent version, enabling word- and character-level evaluations under both audio and silent conditions. We evaluate five state-of-the-art MLLMs in agent mode on PEN-EVAL. Results show that GPT-6.3 Astra was the only model capable of recovering complete words, achieving 84\% strict accuracy in the audio condition and 93\% in the silent condition, with a spelling accuracy of up to 99\%. We further analyze the model's trajectory reconstruction process, reasoning strategies, and error patterns, aiming to provide insights for future robust multimodal agent design.

\section{The PEN-EVAL Evaluation Suite}\label{sec:suite}

\subsection{Design Principles}
PEN-EVAL tests whether an agent can infer handwriting from pen-barrel motion when the tip and written trace are hidden. We selected the vocabulary to vary word length, capitalization, and letter composition.

\paragraph{Word length.}
Short words provide few strokes and little linguistic context, which can make letters with similar motion patterns difficult to distinguish. Longer words require the agent to locate letter boundaries, retain the order of previously identified letters, and resolve ambiguous endings over a longer sequence. We included comparable numbers of words with up to five letters and words with six or more to limit the influence of any one length range on aggregate accuracy.

\paragraph{Capitalization.}
Uppercase and lowercase forms can differ in stroke structure, height, and range of motion.
Words written entirely in uppercase or lowercase test whether the agent can identify a consistent pattern across a word. Words with an initial capital also require a comparison of the first letter with those that follow. Scoring spelling and capitalization separately lets us distinguish errors in letter identity from errors in case.

\paragraph{Alphabet coverage.}
We selected English words composed exclusively of letters, excluding spaces, digits, hyphens, and other symbols. The vocabulary covers all 26 letters in a variety of combinations. It therefore presents a range of local motion patterns while preserving the spelling regularities that can help an agent resolve ambiguous letters.

\subsection{Vocabulary Composition}

The benchmark contains 100 distinct English words, each associated with a separate recording and a case-sensitive reference transcription. The vocabulary contains 714 letters, with a mean of 7.14 letters per word. Tables~\ref{tab:length} and~\ref{tab:caps} summarize the distributions of word length and capitalization. Words of 2--5 letters account for 52\% of the vocabulary, those of 6--9 letters for 17\%, and those of 10--15 letters for 31\%. This range allows us to examine how prediction accuracy varies with sequence length. Of the 100 words, 47 are lowercase, 15 have an initial capital followed by lowercase letters, and 38 are uppercase. Counting letters without regard to case, the vocabulary covers the entire English alphabet. The most frequent letters include \textit{E}, \textit{I}, \textit{N}, \textit{T}, \textit{O}, and \textit{A}. Less frequent letters such as \textit{J}, \textit{Q}, and \textit{Z} contribute additional stroke patterns for character-level error analysis.

\begin{figure}[!t]
\centering
\setlength{\tabcolsep}{1.2pt}
\renewcommand{\arraystretch}{0.88}
\begin{tabular}{@{}cccc@{}}
\includegraphics[width=.30\linewidth]{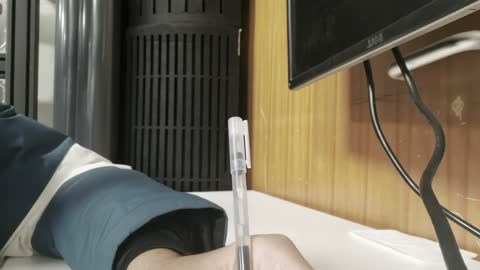} & \includegraphics[width=.30\linewidth]{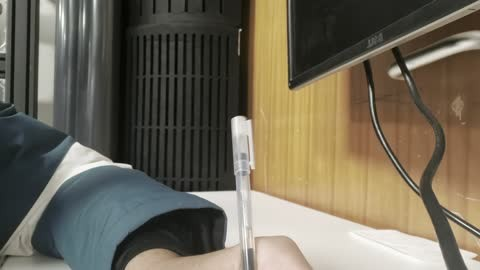} & \includegraphics[width=.30\linewidth]{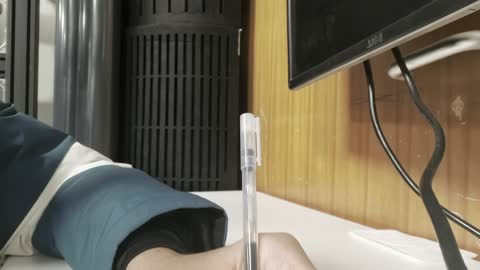} \\[1pt]
\includegraphics[width=.30\linewidth]{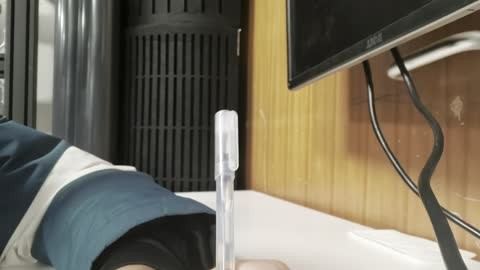} & \includegraphics[width=.30\linewidth]{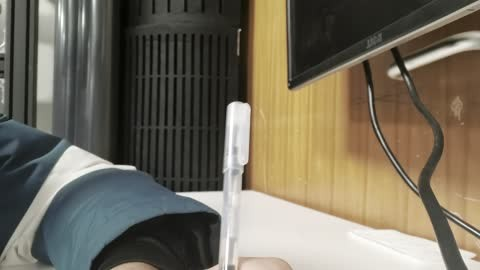} & \includegraphics[width=.30\linewidth]{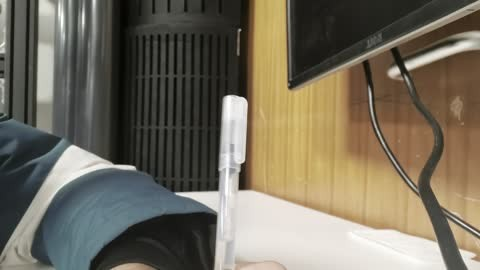} \\[1pt]
\includegraphics[width=.30\linewidth]{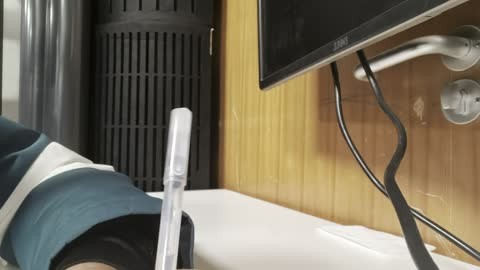} & \includegraphics[width=.30\linewidth]{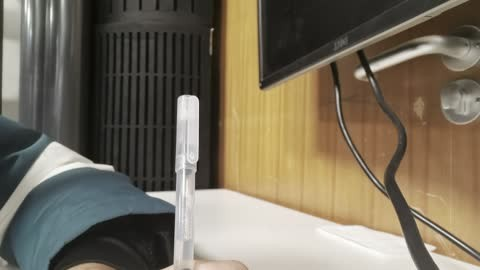} & \includegraphics[width=.30\linewidth]{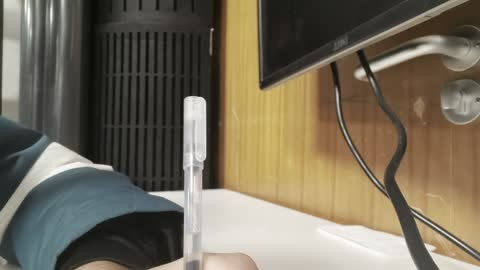} 
\end{tabular}
\vspace{-5pt}
\caption{Sample frames for \textit{CAT}, \textit{Ox}, and \textit{entrepreneurial}, from top to bottom. Each row shows four successive moments in the same recording, from left to right.}\label{fig:frames}
\vspace{-10pt}
\end{figure}

\subsection{Data Collection}

\paragraph{Recording setup.}
To limit variation in writing style, equipment, and recording conditions, one person wrote all 100 words on paper with the same pen. We recorded each word from start to finish in a separate clip so that every motion sequence maps to one reference word. The camera looked down obliquely from above and to the writer's left. Its position, height, viewing angle, and focal length remained fixed. The writer maintained a natural posture and aimed to keep writing speed, pen pressure, and hand repositioning consistent. Figure~\ref{fig:frames} shows the field of view for three examples.

\paragraph{Video streams.}
All clips use the MP4 container and H.265/HEVC Main 10 encoding. We recorded at $1920\times1080$ pixels, approximately 30 frames per second, and a color depth of 10 bits. The mean video bitrate was 6.02 Mbps. Together, the 100 original video streams contain 18,776 frames and span 625.80 seconds. Individual clips contain 64--392 frames and last 2.13--13.07 seconds.

\paragraph{Audio processing.}
The original recordings include writing sounds encoded in AAC-LC at 48 kHz. To create the silent condition, we removed the audio tracks without re-encoding, cropping, or resampling the video.
We verified that the encoded video packets and presentation timestamps were identical within each pair. The resulting 200 files form 100 pairs with identical visual content.

\subsection{Evaluation Metrics}\label{sec:metrics}
To comprehensively evaluate model performance on the pen-barrel trajectory reasoning task, and to further disentangle the model's capabilities in recognizing word spelling and letter capitalization, we employ a set of complementary evaluation metrics. These metrics measure the discrepancies between the model's predictions and the ground truth from both word-level and character-level perspectives. Specifically, the word-level metrics assess the model's holistic inference capability regarding the written content, while the character-level metrics quantify the deviation between the predictions and the ground truth, providing a basis for fine-grained error analysis.

Let $N$ denote the total number of evaluation samples. For the $i$-th sample, let $W_i$ represent the ground-truth word and $\widehat{W}_i$ denote the model's first-choice prediction. Let $\mathbb{I}(\cdot)$ be the indicator function, which evaluates to 1 if the given condition is true, and 0 otherwise. We adopt the following four evaluation metrics.

\begin{table}[!t]
\centering\small
\caption{Models, developers, and access platform and execution mode in PEN-EVAL.}\label{tab:models}
\begin{tabular*}{\linewidth}{@{\extracolsep{\fill}}ccccc@{}}
\toprule
Model & Developer & Access Platform & Execution Mode & Reasoning Effort \\
\midrule
GPT-6.3 Astra & OpenAI & Codex & Agent & Max\\
GPT-6.2 Astra & OpenAI & Codex & Agent & Max \\
GPT-6.2 Sol & OpenAI & Codex & Agent & Max \\
Gemini 4 Carbon & Google DeepMind & Antigravity & Agent & High \\
Grok 4.7 & SpaceXSI & Cursor & Agent & Default \\
\bottomrule
\end{tabular*}
\vspace{-10pt}
\end{table}

\paragraph{Strict accuracy (SA).}
This metric measures the proportion of samples in which the model's predictions are exactly identical to the reference words. A sample is deemed correctly predicted only if the letter composition, sequential order, and capitalization of the predicted word are all consistent with those of the reference word.
\begin{equation}\label{eq:sa}
  \mathrm{SA}=\frac{1}{N}\sum_{i=1}^{N}\Ind\!\left(\widehat W_i=W_i\right)\times100\%.
\end{equation}

\paragraph{Case-only error rate (COER).}
This metric measures the proportion of samples where the model correctly infers the spelling of the word but fails to accurately reproduce the capitalization of the original writing. Specifically, a sample is classified as a case-only error when the prediction exactly matches the reference word after ignoring case, but the original strings differ.
\begin{equation}\label{eq:coer}
  \mathrm{COER}=\frac{1}{N}\sum_{i=1}^{N}\Ind\!\left(\widehat W_i\ne W_i\ \land\ \ToLower{\widehat W_i}=\ToLower{W_i}\right)\times100\%.
\end{equation}

\paragraph{Spelling accuracy (SpA).}
This metric evaluates the model's ability to correctly infer word spelling under case-insensitive conditions. A prediction is considered spelling-correct as long as its letter composition and sequential order exactly match those of the reference word.
\begin{equation}\label{eq:spa}
  \mathrm{SpA}=\frac{1}{N}\sum_{i=1}^{N}\Ind\!\left(\ToLower{\widehat W_i}=\ToLower{W_i}\right)\times100\%.
\end{equation}

\paragraph{Character error rate (CER).}
We compute the Levenshtein distance between each prediction and its reference after converting both to lowercase. The distance $d_{\mathrm{Lev}}$ counts the minimum number of insertions, deletions, and substitutions required to transform one string into the other. We sum the distances over all samples and normalize by the total number of reference letters.
\begin{equation}\label{eq:cer}
  \mathrm{CER}=\frac{\sum_{i=1}^{N}d_{\mathrm{Lev}}\!\left(\ToLower{\widehat W_i},\ToLower{W_i}\right)}{\sum_{i=1}^{N}|W_i|}\times100\%.
\end{equation}
Here $|W_i|$ is the reference length.
For PEN-EVAL, $N=100$ and $\sum_i |W_i|=714$.
Lower CER indicates closer agreement with the reference. Insertions can push the total edit count above the number of reference letters, so CER can exceed $100\%$.

Every case-insensitively correct prediction is either an exact match or a case-only error.
It follows that
\begin{equation}\label{eq:sum}
  \mathrm{SpA}=\mathrm{SA}+\mathrm{COER}.
\end{equation}
Defining the spelling error rate as $\mathrm{SpER}=100\%-\mathrm{SpA}$ gives three mutually exclusive and exhaustive outcomes that satisfy
\begin{equation}\label{eq:total}
  \mathrm{SA}+\mathrm{COER}+\mathrm{SpER}=100\%.
\end{equation}
Together, these measures distinguish how often a model recovers the full word, how often it misses only the case, and how far its spelling errors deviate from the reference.

\section{Experiments}\label{sec:exp}

\begin{table}[htbp]
    \centering
    \caption{
        Overall performance of different models on PEN-EVAL. All metrics are reported as percentages. \(\uparrow\) indicates higher is better, while \(\downarrow\) indicates lower is better.
    }
    \label{tab:overall-performance}
    \small
    \setlength{\tabcolsep}{6pt}
    \renewcommand{\arraystretch}{1.2}
    \begin{tabular*}{\linewidth}{@{\extracolsep{\fill}}lcccc@{}}
        \toprule
        \textbf{Model}
        & \textbf{SA} \(\uparrow\)
        & \textbf{COER} \(\downarrow\)
        & \textbf{SpA} \(\uparrow\)
        & \textbf{CER} \(\downarrow\) \\
        \midrule
        GPT-6.3 Astra (Audio) & 84.00\% & 11.00\% & 95.00\% & 1.40\% \\
        GPT-6.3 Astra (Silent) & \textbf{93.00\%} & 6.00\% & \textbf{99.00\%}
        & \textbf{0.56\%} \\
        GPT-6.2 Sol & 0.00\% & N/A & 0.00\% & 94.96\% \\
        GPT-6.2 Astra & 0.00\% & N/A & 0.00\% & 95.24\% \\
        Grok 4.7 & 0.00\% & N/A & 0.00\% & 102.24\% \\
        Gemini 4 Carbon & 0.00\% & N/A & 0.00\% & 87.68\% \\
        \bottomrule
    \end{tabular*}
    \vspace{-10pt}
\end{table}

\subsection{Models}
To comprehensively evaluate the performance of current Large Language Models on the pen barrel trajectory reasoning task, we selected five representative advanced models from three distinct research institutions for assessment. These models span three mainstream series—GPT, Gemini, and Grok—and exhibit distinct characteristics in visual understanding, complex reasoning, and multimodal information processing.

GPT-6.3 Astra~\cite{openai2026gpt63} is OpenAI's flagship model designed for demanding tasks, including visual and spatial reasoning. We also evaluated two variants of GPT-6.2~\cite{openai2026gpt62}: Astra, which targets complex reasoning tasks, and Sol, which balances performance with computational efficiency. Including both variants alongside GPT-6.3 Astra enables performance comparisons within a single model generation as well as across successive generations. Gemini 4 Carbon~\cite{deepmind2026gemini4}, a multimodal model developed by Google DeepMind, supports text, image, audio, and video inputs. Its long context window and multi-step reasoning capabilities are particularly well-suited for tasks requiring the integration of subtle motion cues across frame sequences. Grok 4.7~\cite{spacexsi2026grok47} supports visual inputs, complex reasoning, and agentic tasks. Its inclusion broadens the comparative analysis of how different model families interpret pen motion.

\subsection{Evaluation Protocol}
\paragraph{Video Assignment and Randomization.}
All five agents were evaluated on the 100 original videos with audio. Each agent accessed the video files for the corresponding condition directly through a designated directory; we did not pre-extract keyframes, crop regions of interest, or provide processed trajectory data. Agents were free to invoke tools such as file reading, video decoding, and image processing, and to independently determine the sampling rate and analysis strategy. To eliminate potential ordering bias, we applied the Fisher--Yates shuffling algorithm using Python's secrets.SystemRandom module to generate a seedless random permutation of the 100 video identifiers. After randomization, 99 videos received new identifiers, and only one video coincidentally retained its original identifier. To avoid naming conflicts, we adopted a two-stage renaming procedure based on temporary filenames and applied the identical permutation to the reference transcripts, ensuring a strict correspondence between each video and its ground-truth word.

\paragraph{Audio and Silent Conditions.}
To investigate the contribution of auditory information, we evaluated GPT-6.3 Astra on the shuffled video set under two conditions: an audio condition that preserved the original audio track, and a silent condition in which the audio was removed while the visual content was retained. Both conditions shared the same random permutation of video identifiers, ensuring a consistent mapping between filenames and recorded videos. We verified that the encoded visual content of all 100 video pairs was identical, thereby supporting direct sample-level comparisons.

\paragraph{Batch Submission and Session Isolation.}
For each model and condition, we provided a directory containing all 100 videos and issued a single standardized task prompt. Each agent independently determined the inspection order and analysis pipeline. To minimize information carryover, every evaluation was launched in a new conversation with cross-session memory disabled, and all 100 videos were processed sequentially within a shared context without intermediate resets. We enforced strict directory isolation, granting agents access only to the video files for the current condition; ground-truth transcripts, identifier mappings, external video sets, and results from previous runs were inaccessible during inference. Each model received the complete task only once under the corresponding condition, and was permitted to repeatedly read videos, adjust parameters, and revise intermediate predictions during execution, without a unified limit on execution time, token budget, or number of tool calls. Evaluation was based on the finally submitted predictions, and tasks were not resubmitted or selectively retained based on prediction correctness.

\paragraph{Task Instructions and Autonomous Tool Use.}
We used a unified task prompt instructing agents to infer the handwritten content from the motion of the pen barrel, and to use writing sounds as auxiliary evidence when an audio track was present. All agents were allowed to independently plan their analysis pipelines and select tools, with no additional restrictions on tool choice, invocation order, or number of calls, and no task-specific skills were preinstalled or preprocessing scripts provided. For each video, agents were required to return a single preferred word, and could optionally provide up to two alternative predictions with confidence estimates for subsequent error analysis. During execution, the researchers did not participate in any content analysis, feature extraction, or result correction, providing only necessary permission confirmations and technical support, and offered no hints or feedback related to the reference transcripts, thereby ensuring the independence of the evaluation.

\paragraph{Data Processing and Results Analysis}
After collecting all predictions, we used regular expressions to extract the predicted letter strings, strictly preserving the original character order and capitalization. Each preferred prediction was then matched with its corresponding reference transcript according to the identifier mapping for the specific evaluation run, and the four evaluation metrics defined in Section~2.4 were computed. All evaluations were conducted on the same 100 English words, and a unified scoring criterion was applied across different models and experimental conditions. To analyze error patterns, we performed a multi-dimensional analysis covering error categories, word length, and capitalization patterns. For the audio and silent conditions, we conducted paired comparisons using the shared randomized identifiers to examine sample-level performance changes. To ensure comparability, we applied unified parsing and anomaly-handling rules to the outputs of all agents: for predictions containing multiple candidates, only the explicitly designated preferred prediction was extracted for computing the primary metrics, while the remaining candidates were used for supplementary error analysis. Missing predictions, malformed outputs, duplicate records, and unparseable results were flagged and processed according to unified rules. The entire extraction procedure was not manually corrected based on the reference transcripts, so as to avoid introducing subjective bias.

\subsection{Results}\label{sec:results}
GPT-6.3 Astra was the only agent capable of recovering complete words. Under the audio condition, it achieved 84\% strict accuracy, 95\% spelling accuracy, and a 1.40\% CER. In contrast, GPT-6.2 Sol, GPT-6.2 Astra, Grok 4.7, and Gemini 4 Carbon failed to correctly spell one of the word. The marked performance gap between GPT-6.3 Astra and the two GPT-6.2 variants underscores the substantial capability variations that can occur even within a single model family. For most evaluated agents, inferring entire words from indirect motion cues remains a highly challenging task.

Considering that the friction sounds generated during handwriting may provide additional cues for determining stroke onsets, offsets, and pen-lifting states, we further evaluated the performance of GPT-6.3 Astra in the silent condition. Surprisingly, after removing the handwriting audio track, the model's strict accuracy increased from 84\% to 93\%, spelling accuracy rose from 95\% to 99\%, and the character error rate decreased from 1.40\% to 0.56\%, representing a relative reduction of 60\%. This indicates that in the current experimental setup, GPT-6.3 Astra can accurately infer the vast majority of target words relying solely on visual motion information, and the additional auditory information did not yield the expected performance improvement. We hypothesize that non-stroke-related sounds generated during the writing process and the analysis strategies adopted by the model under different modalities may have contributed to this phenomenon.

\section{Analysis}
\label{sec:pen-analysis}

\begin{figure}[!t]
  \centering
  \includegraphics[width=\linewidth]{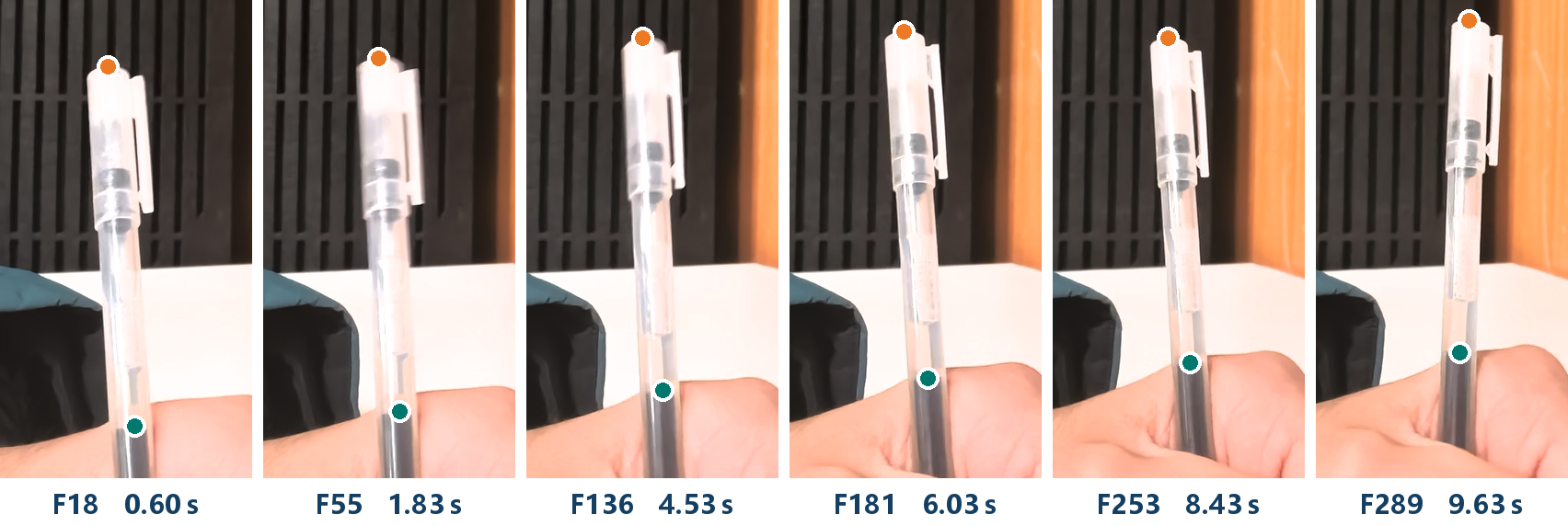}
  \vspace{-15pt}
  \caption{Pen-barrel keypoints at six stages of writing. Orange
  markers indicate the top center of the cap. Green markers indicate
  the center of the upper edge of the ink refill. Frame numbers and
  timestamps in seconds appear below each frame.}
  \label{fig:pen-keypoints}
  \vspace{-5pt}
\end{figure}

\begin{figure}[!t]
  \centering
  \includegraphics[width=0.95\linewidth]{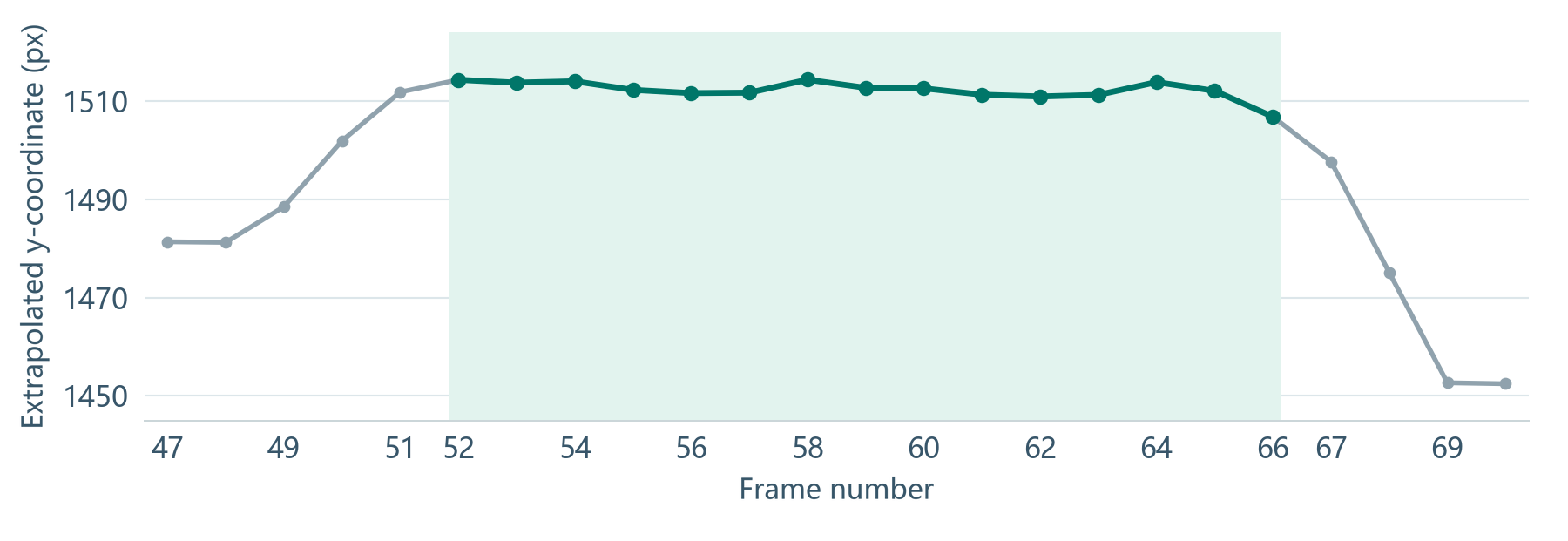}
  \vspace{-15pt}
  \caption{Selection of a candidate writing interval.}
  \label{fig:pen-interval}
  \vspace{-10pt}
\end{figure}

\subsection{GPT-6.3 Astra Inference Process}
By integrating tool call logs, intermediate computations, trajectory plots, and per-sample records from the GPT-6.3 Astra evaluation, we systematically analyzed the model's handwriting inference process. Under the condition where both the pen tip and ink trace were invisible, the model extracted the pen barrel's spatiotemporal dynamics via computer vision tools, estimated the pen tip's relative trajectory, and identified character structures using its visual comprehension capabilities, ultimately inferring the written content by integrating linguistic knowledge.

Based on the functional role of each step, we categorized the inference process into five stages: pen-barrel detection and pose estimation, trajectory reconstruction, writing state determination and segmentation, character feature extraction and candidate interpretation, and whole-word inference with capitalization recovery. Specifically, the pen barrel's position and pose provide the foundation for trajectory reconstruction, while writing state determination distinguishes actual writing from pen-moving actions. The geometric features of local trajectories and whole-word spelling rules jointly guide character interpretation. When encountering overlapping strokes, ambiguous boundaries, or similar glyphs, the processing logs indicate that the model iteratively re-extracted local trajectories, adjusted projection parameters, and compared multiple reconstruction results to verify candidate readings.

To further illustrate the relationship between pen-barrel kinematics and character structure, we selected the word \textit{simultaneously} as a representative sample for frame-by-frame review and visual analysis of key intermediate results.

\subsubsection{Pen-Barrel Detection and Pose Estimation}
Since the pen tip and the ink trace on the paper cannot be directly observed in the video, the position and pose variations of the pen barrel constitute the primary visual evidence for the model to infer the written content. Both the translation and rotation of the pen barrel will cause changes in the position of the pen cap. Therefore, tracking only the top of the cap makes it difficult to accurately reflect the pen tip's motion. Consequently, the model invoked computer vision tools to extract the endpoints of the pen cap and the edge features of the barrel frame by frame, recording their positional changes and estimating the axis direction of the pen barrel. In the silent condition, the model also refined the axis direction by matching the cross-sectional features at different heights along the barrel, and extracted the apparent scale variations of the pen cap to provide a reference for subsequent geometric extrapolation. To address the local jitter and abrupt position changes during tracking, the model integrated information from adjacent frames for outlier correction and smoothing, obtaining a continuous sequence of position and pose estimates for the pen barrel. As shown in Figure~\ref{fig:pen-keypoints}, we selected the center of the pen cap top and the center of the upper edge of the ink refill as tracking feature points in a typical sample, presenting their localization results at six distinct time points.

\begin{figure}[!t]
  \centering
  \includegraphics[width=0.92\linewidth]{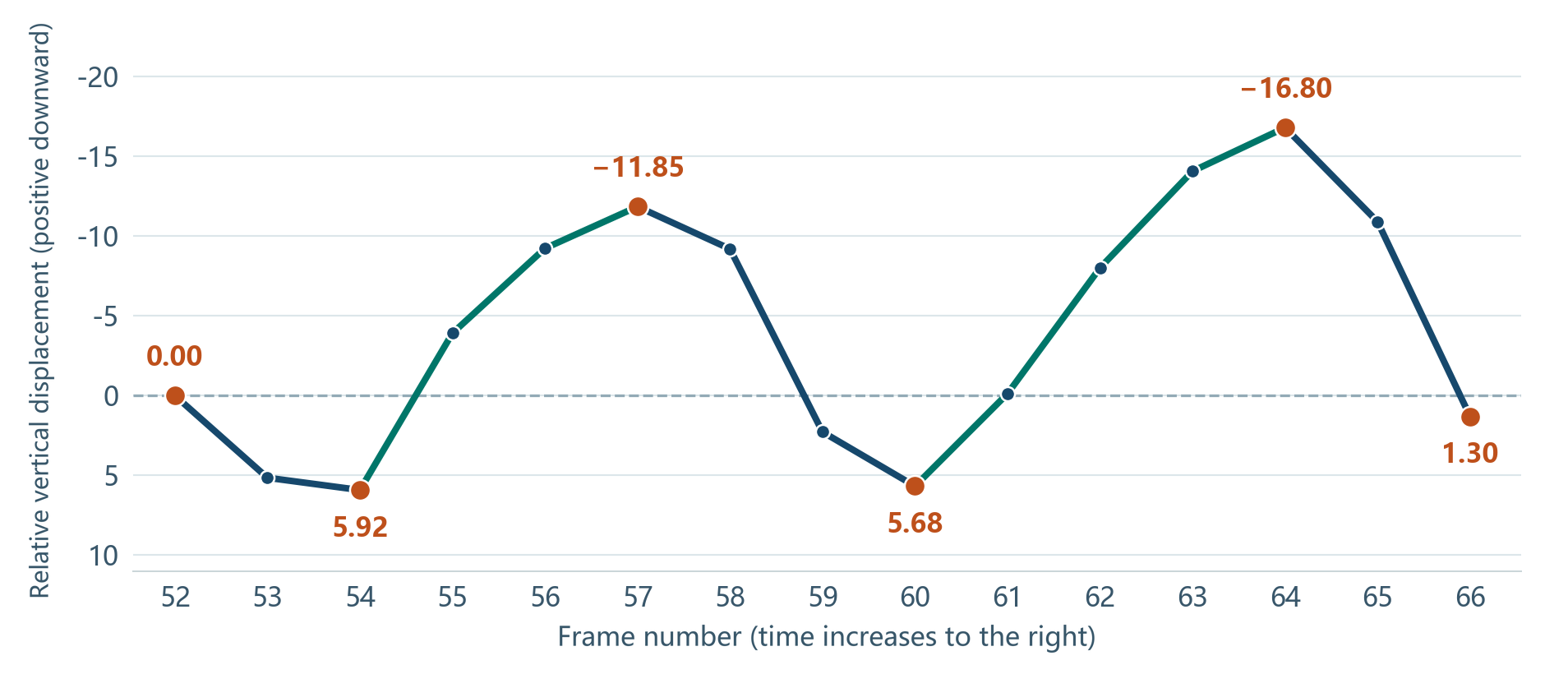}
  \vspace{-15pt}
  \caption{Vertical turning points and movement units.}
  \label{fig:pen-turns}
  \vspace{-10pt}
\end{figure}

\subsubsection{Pen-Tip Trajectory Reconstruction and Geometric Projection}
After obtaining the pen barrel's position and pose sequence, the model extrapolates along the barrel axis toward the pen tip using its geometry and frame-to-frame pose variations, yielding a reference point that approximates the pen tip's motion. Changes in this point across consecutive frames provide local motion cues for writing. Because the pen tip is invisible, the extrapolation distance directly determines the shape of the estimated trajectory. During evaluation, the model dynamically adjusted this distance according to the pen cap's apparent scale and the barrel's tilt angle, comparing local contours, motion directions, and inter-stroke relationships across projection parameters. For samples with severe overlaps or unclear local structure, it further tuned the projection parameters to visually verify different reconstruction results.

In addition, wrist movement introduces both global progression and local stroke motion into the pen-barrel trajectory. To isolate local writing actions, the model applied smoothing, slow-trend correction, and orientation adjustment, extracting features such as inflections, loops, and reciprocating variations. In the silent condition, it further adjusted horizontal trajectory spacing according to frame order to reduce the impact of overlaps on character interpretation. This processing converts the frame-level pen-barrel motion into a 2D trajectory with visualizations, providing visual evidence for subsequent writing-state determination and character-structure recognition.

\subsubsection{Stroke Segmentation and Letter Boundaries}
During writing, the pen barrel's kinematics encompass actual writing strokes, inter-stroke shifts, and inter-character transitions. Directly connecting all frame positions may cause pen-lifting trajectories to overlap with writing strokes, thereby interfering with character structure recognition. Therefore, the model estimates writing and pen-moving states based on the kinematic features of the pen barrel.

In the silent condition, the model estimates pen-down and pen-moving regions by fitting local trends of the extrapolated reference point's longitudinal position and analyzing its deviations. In the visualizations, suspected pen-moving trajectories are dimmed to highlight continuous writing structures. In the audio condition, the model extracts high-frequency audio energy, aligns the audio-visual streams, and integrates changes in the pen cap's apparent length, barrel position, and tilt angle to infer pen-paper contact intervals. Since friction, re-contact, and collisions all generate acoustic responses, audio peaks do not strictly correspond to stroke counts.

As shown in Figure~\ref{fig:pen-interval}, the reference point's longitudinal coordinate stabilizes after rapid changes, followed by significant variation. Based on this, frames 52--66 are selected as the candidate writing segment. Using the segment's initial frame as a reference, geometric projection yields a relative longitudinal displacement sequence. Figure~\ref{fig:pen-turns} shows directional inflections at frames 54, 57, 60, and 64. Bounded by the segment endpoints and internal inflections, this segment is divided into five longitudinal motion units (downward, upward, downward, upward, and downward). Since single characters may involve multiple inflections or consist of discontinuous segments, no one-to-one correspondence exists among motion units, writing segments, and characters.

\subsubsection{Feature Extraction and Candidate Letter Identification}
After acquiring the 2D motion trajectory and candidate writing segments, the model leverages visual understanding to extract structural geometric features from the visualized trajectories. Based on sample-by-sample interpretation records, primary visual cues include opening directions, closed loops, line-curve combinations, stroke intersections, repeated arches, vertical extensions, and relative stroke positions. For characters with distinct geometric features, local contours in the reconstructed trajectories provide direct evidence for recognition. For instance, two consecutive arches support the identification of the lowercase \textit{m}, while horizontal-vertical stroke intersections help distinguish \textit{t}, \textit{f}, and \textit{l}.

Beyond static contours, the temporal order embedded in the motion trajectory is crucial for differentiating similar glyphs. Because strokes may spatially overlap during writing, observing the overall contour alone is insufficient to determine the writing sequence. By integrating appearance order, motion direction, and repeated variations across different positions, the model further identifies the character structures corresponding to local motions.

\begin{figure}[!t]
  \centering
    \includegraphics[width=0.92\linewidth]{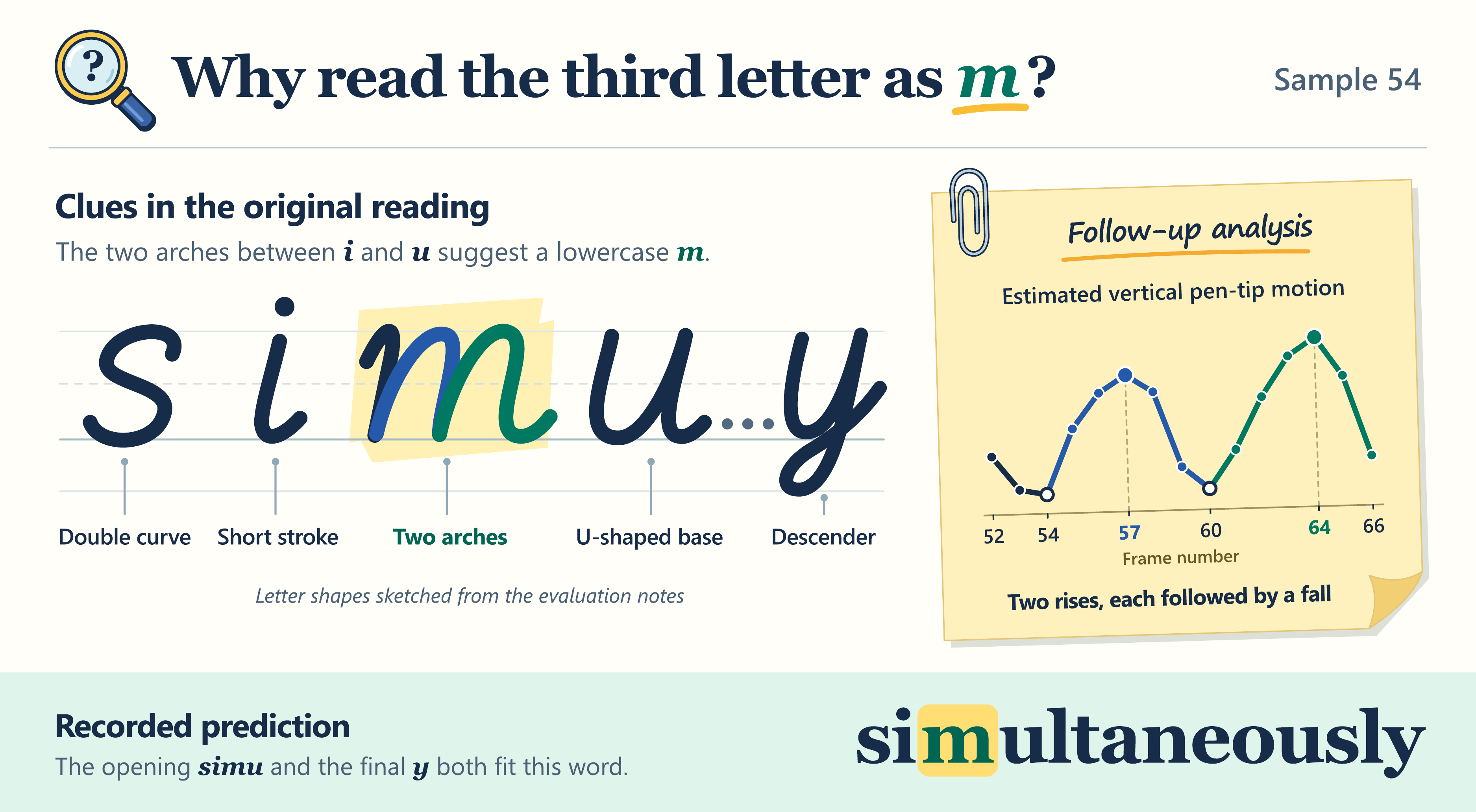}
    \caption{Candidate letter disambiguation using local motion features and word-level spelling constraints. The third letter of \textit{simultaneously} is used as an illustrative example.}
    \label{fig:pen-letter-disambiguation}
    \vspace{-10pt}
\end{figure}

Taking the motion segment in Figure~\ref{fig:pen-turns} as an example, it exhibits two consecutive rises and falls following a short initial downstroke, temporally matching the double-arch structure of the lowercase \textit{m}. Although certain trajectories overlap in the 2D projection, the longitudinal displacement sequence preserves the two repeated movements, providing evidence to distinguish \textit{m} from the single-arched \textit{n}. For characters with similar geometric structures or missing local trajectories, the model compares plausible interpretations by analyzing spatial relationships between adjacent strokes and contour variations across different projections.

\subsubsection{Whole-word Inference with Capitalization Recovery}
Since the pen tip trajectory is indirectly estimated, localization errors, projection variations, stroke overlaps, and pen-lift misjudgments may distort local glyphs, yielding multiple plausible interpretations. To resolve these ambiguities, the model infers complete words by evaluating candidate sequences against adjacent letter combinations, English spelling rules, and affix structures. However, insufficient visual evidence may lead to erroneous spelling completion.
For capitalization recovery, the model relies on relative letter heights, vertical extents, stroke arrangements, and intra-word consistency. Structurally distinct pairs (e.g., \textit{A}/\textit{a}, \textit{E}/\textit{e}) are readily distinguished by local contours, whereas morphologically similar pairs (e.g., \textit{C}/\textit{c}, \textit{O}/\textit{o}, \textit{S}/\textit{s}) require comparing relative heights and movement amplitudes against neighboring letters.

\subsection{Local Letter Identification and Word-Level Spelling Constraints}
During handwriting inference, local character interpretation is constrained by the whole-word spelling structure. Because of geometric projection errors during trajectory reconstruction and the overlapping motion features of different letters, the trajectory contour of a single character is often insufficient to uniquely determine its category. Therefore, the model reassesses ambiguous local glyphs by integrating adjacent character arrangements, common letter combinations, and English orthography.

As illustrated in Figure~\ref{fig:pen-letter-disambiguation}, the initial strokes of Sample~54 sequentially exhibit distinct structural features, including a double curve, a short vertical stroke, consecutive double arches, and a U-shaped base, which align with the letter sequence \textit{simu}. Specifically, the double-arch structure situated between the strokes corresponding to the letters \textit{i} and \textit{u} is highly consistent with the typical glyph features of a handwritten lowercase \textit{m}. Subsequent frame-by-frame analysis further substantiates this visual assessment. Within the writing segment corresponding to the third letter, the estimated pen-tip trajectory demonstrates two consecutive ascents and descents, reaching local maxima at frames~57 and~64, respectively. Furthermore, the recognized initial sequence \textit{simu}, combined with the characteristic descending stroke of the terminal letter \textit{y}, provides robust contextual evidence for inferring the complete word \textit{simultaneously}. This case demonstrates that local motion features and structural relationships among adjacent letters can effectively complement one another, thereby facilitating the resolution of character-level ambiguity and the accurate identification of the complete word.

\subsection{Comparison of the Audio and Silent Conditions}

\begin{table}[!t]
  \centering
  \caption{Acoustic events, estimated pen-contact intervals, and
  reference letters in the audio condition.}
  \label{tab:pen-acoustic}
  \setlength{\tabcolsep}{20pt}
  \small
  \begin{tabular}{@{}lc@{}}
    \toprule
    Measure & Value \\
    \midrule
    Videos & 100 \\
    Letters in the reference words & 714 \\
    Detected acoustic peaks & 1,936 \\
    Estimated pen-contact intervals & 1,180 \\
    Mean number of peaks per video & 19.36 \\
    Mean number of contact intervals per video & 11.80 \\
    Mean number of letters per video & 7.14 \\
    Videos with more peaks than contact intervals & 96 \\
    Videos with equal numbers of contact intervals and letters & 7 \\
    \bottomrule
  \end{tabular}
  \vspace{-10pt}
\end{table}

To investigate the impact of audio information on handwriting inference, we evaluated GPT-6.3 Astra on 100 identical handwriting videos in two conditions: the audio condition and the silent condition. Results show that strict accuracy was 84\% in the audio condition and increased by 9 percentage points to 93\% in the silent condition. Spelling accuracy reached 95\% and 99\%, respectively.

To further analyze this phenomenon, we performed a paired comparison of the trajectory visualizations, tool processing logs, and sample-by-sample interpretation rationales between the two conditions. The results reveal discrepancies in writing state determination, trajectory reconstruction, local character structure interpretation, and capitalization recovery. Notably, in samples with brief writing durations, overlapping strokes, or similar upper/lowercase forms, identical pen-barrel motion information processed differently may yield divergent character interpretations, ultimately affecting the final word recognition.

\subsubsection{Estimating Pen Contact}
During writing, friction from pen-tip contact, impact sounds from pen-down actions, and acoustic variations after pen-lifting provide additional cues for temporal grounding. In the audio condition, the model integrates the visual motion of the pen barrel with acoustic features to estimate the time intervals of potential pen-paper contact.

According to the logs from the audio condition, the model processed the audio at a 48~kHz sampling rate, using a 20~ms window and a 5~ms hop to extract high-frequency energy variations (5--17~kHz). After subtracting the background noise baseline, peak detection thresholds were determined based on the intensity distribution of each video, and adjacent peaks with short intervals were filtered. The extracted acoustic features were then temporally aligned with the pen barrel's motion. Combined with variations in the pen cap's position, apparent length, and barrel tilt angle, these features helped identify the onsets and offsets of writing actions. However, continuous friction can generate multiple local peaks, and variations in pen pressure, writing speed, and paper friction also affect sound intensity. Consequently, an acoustic peak does not necessarily indicate a new writing action, nor can the interval between peaks serve as a direct boundary for strokes or characters.

To analyze the correspondence between acoustic events and writing actions, we statistically analyzed the number of detected acoustic peaks, estimated pen-contact intervals, and reference letters across the 100 videos in the audio condition, as shown in Table~\ref{tab:pen-acoustic}. Statistical results show that, on average, detected acoustic peaks per video exceeded reference letters per video. In 96 videos, the peak count also exceeded the number of estimated pen-contact intervals, and in only 7 videos did the number of estimated pen-contact intervals equal the number of reference letters. This indicates complex correspondences among acoustic events, writing actions, and characters: a single character may involve multiple pen contacts, while one continuous stroke may span multiple characters. In the silent condition, the model determines writing states via the spatial and temporal dynamics of the pen barrel. Specifically, it estimates the trend of the extrapolated reference point's vertical position, identifies suspected pen-lift regions based on deviations from this local trend, and reduces their visual prominence in trajectory plots to highlight continuous writing strokes. The two conditions employ distinct state-determination strategies. The audio condition uses acoustic events to locate writing actions but must resolve their correspondence with visual motions. Conversely, the silent condition relies on positional data, local trends, and trajectory continuity. When acoustic-to-writing correspondence is weak, acoustic cues may increase the difficulty of segment attribution, subsequently degrading character structure recognition.

\subsubsection{Trajectory Reconstruction and Letter Identification}

\begin{table}[!t]
  \centering
  \caption{Differences in letter identification for selected samples.}
  \label{tab:pen-samples}
  \footnotesize
  \setlength{\tabcolsep}{3pt}
  \begin{tabularx}{\linewidth}{@{}ccc>{\centering\arraybackslash}X@{}}
    \toprule
    Reference & Audio & Silent & Main difference \\
    \midrule
     \textit{Cup} & \textit{cat} & \textit{Cup}
       & Grouping of the final descender and return curve \\
     \textit{Owl} & \textit{owl} & \textit{Owl}
       & Height of the initial loop relative to later letters \\
     \textit{Joy} & \textit{Joy} & \textit{joy}
       & A top bar or a separate dot on the first letter \\
     \textit{entrepreneurial} & \textit{entrepreneurial}
       & \textit{entrepreneurship} & Overlapping strokes and
       completion of the word ending \\
    \bottomrule
  \end{tabularx}
  \vspace{-10pt}
\end{table}

Beyond writing state determination, the audio and silent conditions employ distinct strategies for trajectory reconstruction and character interpretation. Since the pen tip is occluded, the model estimates the writing trajectory based on the pen barrel's geometry and motion. This process is influenced by extrapolation distance, motion direction correction, global drift removal, and horizontal spacing adjustment.

In the audio condition, the model extrapolates along the pen barrel's axis to estimate the pen tip's lateral position and corrects slow global hand drift using the pen cap's coordinates. For adjacent segments with distinct pen-lift features, horizontal separation is applied during trajectory rendering to reduce overlap. In the silent condition, the model refines the axis estimation by matching cross-sections at different heights and adjusts the extrapolation distance based on the pen cap's apparent scale. When generating 2D trajectories, it adjusts horizontal spacing using local displacement and frame order, while comparing character contours across different projection parameters. For ambiguous samples, the model re-examines the trajectories within the corresponding time intervals to verify potential character structures.

These discrepancies alter the relative positions, intersections, and heights of local strokes, thereby affecting the model's visual interpretation of identical writing actions. To further analyze the causes of divergent recognition results, representative samples are selected for comparison.

\paragraph{Grouping local strokes.}
As illustrated by the representative examples in Table~\ref{tab:pen-samples}, discrepancies in stroke grouping significantly affect character interpretation. For the reference word \textit{Cup}, the audio condition detected 8 acoustic peaks and estimated 4 pen-contact intervals. During character interpretation, the model misread the initial open arc as a lowercase \textit{c}, the middle small loop and short vertical stroke as \textit{a}, and the final long vertical stroke with a separate crossbar as \textit{t}, ultimately predicting \textit{cat}. In contrast, in the silent condition, the model correctly identified the first letter as an uppercase \textit{C} based on the relative height difference between the initial arc and the middle character. For the final movement, it grouped the descending stroke with the return curve on its right as a lowercase \textit{p}, thereby yielding the correct prediction \textit{Cup}.

Such discrepancies highlight that the attribution of different local strokes within the same movement directly dictates character structure determination. When local motions within a continuous structure are interpreted as independent strokes, the original character contour is altered, thereby forming an alternative plausible word interpretation.

\paragraph{Relative letter height and capitalization.}

\begin{table}[!t]
  \centering
  \caption{Recognition performance and error counts. Changes are
  computed as silent minus audio. The abbreviation pp denotes
  percentage points.}
  \label{tab:pen-scores}
  \small
  \setlength{\tabcolsep}{18pt}
  \begin{tabular}{@{}lccc@{}}
    \toprule
    Metric & Audio & Silent & Change \\
    \midrule
    Strict matches & 84 & 93 & \(+9\) \\
    Strict accuracy & 84.00\% & 93.00\% & \(+9.00\) pp \\
    Spelling accuracy & 95.00\% & 99.00\% & \(+4.00\) pp \\
    Case-only errors & 11 & 6 & \(-5\) \\
    Spelling errors & 5 & 1 & \(-4\) \\
    Total edit distance & 10 & 4 & \(-6\) \\
    Character error rate & 1.40\% & 0.56\% & \(-0.84\) pp \\
    \bottomrule
  \end{tabular}
  \vspace{-10pt}
\end{table}

\begin{table}[!t]
  \centering
  \caption{Strict accuracy by reference capitalization. Changes
  are in percentage points and are calculated from unrounded rates.}
  \label{tab:pen-case}
  \small
  \setlength{\tabcolsep}{4pt}
  \begin{tabular}{@{}lcccccc@{}}
    \toprule
    \multirow{2}{*}{Case pattern} & \multirow{2}{*}{Words}
      & \multicolumn{2}{c}{Audio}
      & \multicolumn{2}{c}{Silent}
      & \multirow{2}{*}{Change} \\
    \cmidrule(lr){3-4}\cmidrule(lr){5-6}
      & & Correct & Accuracy & Correct & Accuracy & \\
    \midrule
    Lowercase & 47 & 45 & 95.74\% & 42 & 89.36\% & \(-6.38\) pp \\
    Initial capital & 15 & 5 & 33.33\% & 13 & 86.67\% & \(+53.33\) pp \\
    Uppercase & 38 & 34 & 89.47\% & 38 & 100.00\% & \(+10.53\) pp \\
    \midrule
    Overall & 100 & 84 & 84.00\% & 93 & 93.00\% & \(+9.00\) pp \\
    \bottomrule
  \end{tabular}
  \vspace{-10pt}
\end{table}

For the reference word \textit{Owl} in Table~\ref{tab:pen-samples}, both conditions correctly identified the sequence of the three letters but differed in capitalization recovery. The audio condition recognized the initial loop as a lowercase \textit{o}, predicting \textit{owl}. In contrast, the silent condition identified it as an uppercase \textit{O} based on the first loop being significantly taller than the main body of the subsequent letter \textit{w}, correctly recovering the capitalization.
However, capitalization recovery in the silent condition was not always more accurate. For example, in the word \textit{Joy}, the audio condition correctly identified the uppercase \textit{J} by recognizing the longer top horizontal stroke and the descending hook, whereas the silent condition interpreted them as a separated dot and a descending hook, predicting \textit{joy}.

These observations indicate that relative character height and local stroke structure are critical factors in capitalization recovery. Divergent trajectory reconstruction and visual interpretation methods often lead to conflicting interpretations of character heights, dots, and horizontal strokes. This discrepancy particularly affects final word recognition for letters with similar upper/lowercase contours or those distinguished primarily by relative size.

\paragraph{Local visual evidence and word-level spelling constraints.}
For words with numerous characters and dense local strokes, the model must also rely on English orthographic rules to interpret character sequences. While linguistic context from adjacent characters narrows down candidate options when geometric contours are incomplete, it may also introduce erroneous spelling completion. As shown in Table~\ref{tab:pen-samples}, during the recognition of the reference word \textit{entrepreneurial}, the audio condition accurately reconstructed the complete word, whereas the silent condition predicted \textit{entrepreneurship}. Although both words share the first 12 letters, their suffixes differ (\textit{ial} vs. \textit{ship}). The silent condition's interpretation logs indicate that the motion trajectories in the suffix region were highly dense; the model interpreted the short arches and height variations within them as the character combination for \textit{ship}, completing the suffix based on English spelling conventions.

Ultimately, while holistic linguistic knowledge assists the model in handling uncertainties within local trajectories, relying on it when local visual evidence is insufficient to distinguish among multiple plausible English words may cause the final prediction to deviate from the actual written content. Consequently, the accurate reconstruction of local character structures and their coordination with holistic orthographic rules emerge as critical factors influencing the recognition of complex words.

\subsubsection{Recognition Performance and Error Analysis}
We paired the predictions for each of the 100 videos and assigned each prediction to one of three mutually exclusive categories. A \emph{strict match} reproduced every letter in the correct order
and case. A \emph{case-only error} matched the reference after conversion to lowercase but differed in capitalization. A \emph{spelling error} required at least one insertion, deletion,
or substitution even after case normalization.

As shown in Table~\ref{tab:pen-scores}, both conditions achieved spelling accuracy of at least 95\%, indicating robust letter-sequence recognition in both conditions. The silent condition showed a slight advantage in spelling accuracy and a lower character error rate. Notably, requiring correct capitalization widened the strict-accuracy gap from 4 to 9 percentage points, identifying capitalization recovery as a primary driver of the performance discrepancy. Furthermore, the predominance of case-only errors suggests that while the model reliably identifies core character structures, it lacks stable discriminative ability for subtle glyph variations and relative height differences between upper and lowercase letters.

\paragraph{Differences across capitalization patterns.}
To further investigate how capitalization recovery affects overall word recognition, the 100 samples were categorized by reference capitalization pattern into lowercase, initial capital, and uppercase, with strict accuracy evaluated in both conditions.

\begin{table}[!t]
  \centering
  \caption{Strict accuracy by word length. Length is measured in
  letters. Changes are in percentage points.}
  \label{tab:pen-length}
  \small
  \setlength{\tabcolsep}{4pt}
  \begin{tabular}{@{}lcccccc@{}}
    \toprule
    \multirow{2}{*}{Length} & \multirow{2}{*}{Words}
      & \multicolumn{2}{c}{Audio}
      & \multicolumn{2}{c}{Silent}
      & \multirow{2}{*}{Change} \\
    \cmidrule(lr){3-4}\cmidrule(lr){5-6}
      & & Correct & Accuracy & Correct & Accuracy & \\
    \midrule
    2--5 & 52 & 39 & 75.00\% & 50 & 96.15\% & \(+21.15\) pp \\
    6--15 & 48 & 45 & 93.75\% & 43 & 89.58\% & \(-4.17\) pp \\
    \midrule
    Overall & 100 & 84 & 84.00\% & 93 & 93.00\% & \(+9.00\) pp \\
    \bottomrule
  \end{tabular}
  \vspace{-10pt}
\end{table}

Table~\ref{tab:pen-case} reveals that the performance gap between the two conditions is primarily driven by words with an initial capital, where accuracy surged from 33.33\% in the audio condition to 86.67\% in the silent condition. An examination of prediction distributions indicates a strong lowercase bias in the audio condition, which frequently misclassified initial-capital words as lowercase and, less often, uppercase words as lowercase. Although the silent condition mitigated this bias, it introduced a converse error by misidentifying some all-lowercase words as having an initial capital, slightly reducing accuracy for this category.

These findings highlight distinct capitalization prediction biases between the two conditions. While the silent condition demonstrated enhanced uppercase recognition, its discrimination between initial capitals and all-lowercase formats remained unstable. This indicates that the model's reliance on relative character height and local glyph features for capitalization recovery is highly susceptible to writing scale variations and trajectory reconstruction biases. Therefore, accurately disentangling natural handwriting size variations from inherent structural differences between upper and lowercase letters is critical for improving the model's capitalization recovery.

\paragraph{Differences across word lengths.}
Word length affects both the number of visible movements available for interpretation and the amount of linguistic context. We grouped the reference words into short words of 2--5 letters and longer words of 6--15 letters.

As shown in Table~\ref{tab:pen-length}, the recognition advantage of the silent condition is primarily concentrated in short words. Among the 52 words containing 2 to 5 letters, the silent condition achieved 11 more correct recognitions than the audio condition, improving strict accuracy by 21.15 percentage points. Conversely, among the 48 longer words, the silent condition yielded 2 fewer correct recognitions than the audio condition.

Short words contain fewer characters, offering limited local structural and contextual cues for interpretation. When misjudgments occur regarding a character's intersections, opening directions, or local stroke attributions, the remaining characters provide insufficient spelling constraints to compensate. For instance, both \textit{Ox} and \textit{OK} are valid letter combinations; relying solely on the initial \textit{O} is insufficient to resolve the ambiguity of the second character, making the spatial relationship of local diagonal strokes critical to the final recognition outcome.

For longer words, adjacent characters provide richer orthographic context, helping to resolve certain local glyph ambiguities. However, as writing duration increases, issues such as overlapping strokes, dense word-ending structures, and variations in relative letter height can still degrade recognition performance.

\paragraph{Comprehensive discussion.}
An integrated analysis of the motion trajectory reconstructions, sample-level interpretations, and quantitative statistics reveals that GPT-6.3 Astra achieves higher overall strict accuracy in the silent condition. This advantage is primarily driven by enhanced structural interpretation of short words and more accurate initial capitalization recovery.

In terms of the reasoning process, acoustic information primarily serves to assist in the temporal localization of writing actions, whereas character classification and capitalization recovery depend predominantly on the geometric structures inherent in the motion trajectories. When the correspondence between audio peaks and actual writing strokes is ambiguous, extraneous acoustic events can introduce additional complexity into motion segmentation and stroke attribution. Conversely, the analytical strategies employed by the silent condition—including the comparison of multiple geometric projection parameters, the verification of local trajectories, and horizontal spacing adjustments—likely improved the distinguishability of certain character structures.

Analysis of the recognition outcomes indicates that the advantage of the silent condition was primarily concentrated in words with initial capitals and short words with sparse strokes. While the silent condition rectified most of these errors, it introduced new misclassifications in all-lowercase words and complex word endings. These findings demonstrate that the model's recognition performance is intricately linked to the fidelity of trajectory reconstruction, local stroke attribution, relative character height assessment, and orthographic constraints.

\section{Conclusion}\label{sec:conclusion}
For multimodal agents, an important challenge is to infer the outcome of an action when the most informative part of the scene is occluded. PEN-EVAL explores this challenge through the task of handwriting, manipulating variables such as word length, capitalization, and the availability of audio. By integrating estimates of pen motion, letter geometry, and linguistic priors, GPT-6.3 Astra successfully recovered the majority of the words. The model's higher accuracy in the silent condition demonstrates that access to an additional modality does not necessarily guarantee performance improvement. This benchmark currently relies on a single writer and a fixed camera angle. Future evaluations involving more writers, viewing angles, and languages will help establish the generalizability of these findings. Furthermore, the results raise privacy concerns: the motion of the pen barrel may reveal a person's written content even when the text never appears on camera. Future work will investigate this risk alongside the robustness of multimodal agents.

\clearpage
\begingroup
\raggedright
\bibliographystyle{iclr2026_conference}
\bibliography{iclr2026_conference}

@inproceedings{hong2025motionbench,
  author    = {Hong, Wenyi and Cheng, Yean and Yang, Zhuoyi and Wang, Weihan and Wang, Lefan and Gu, Xiaotao and Huang, Shiyu and Dong, Yuxiao and Tang, Jie},
  title     = {MotionBench: Benchmarking and Improving Fine-grained Video Motion Understanding for Vision Language Models},
  booktitle = {Proceedings of the IEEE/CVF Conference on Computer Vision and Pattern Recognition},
  year      = {2025},
  url       = {https://openaccess.thecvf.com/content/CVPR2025/papers/Hong_MotionBench_Benchmarking_and_Improving_Fine-grained_Video_Motion_Understanding_for_Vision_CVPR_2025_paper.pdf}
}

@article{munich2002visual,
  author  = {Munich, Mario E. and Perona, Pietro},
  title   = {Visual Input for Pen-Based Computers},
  journal = {IEEE Transactions on Pattern Analysis and Machine Intelligence},
  volume  = {24},
  number  = {3},
  pages   = {313--328},
  year    = {2002},
  doi     = {10.1109/34.990134}
}

@inproceedings{schrapel2018pentelligence,
  author    = {Schrapel, Maximilian and Stadler, Max-Ludwig and Rohs, Michael},
  title     = {Pentelligence: Combining Pen Tip Motion and Writing Sounds for Handwritten Digit Recognition},
  booktitle = {Proceedings of the 2018 CHI Conference on Human Factors in Computing Systems},
  articleno = {131},
  pages     = {1--11},
  year      = {2018},
  doi       = {10.1145/3173574.3173705}
}

@misc{unwritten,
      title={The Unwritten Benchmark: A New Challenge for Multimodal Machine Learning in Abstract Perceptual Reasoning}, 
      author={Garima Arya Yadav and Nilay Yilmaz and Yezhou Yang},
      year={2026},
      eprint={2608.14558},
      archivePrefix={arXiv},
      primaryClass={cs.AI},
      url={https://arxiv.org/abs/2608.14558}, 
}

@inproceedings{hwspy,
  title={HW-Spy: Handwriting Inference by Tracing Pen-Tail Movements},
  author={Huang, Long and Shin, Kang G},
  booktitle={Proceedings of the 2025 ACM SIGSAC Conference on Computer and Communications Security},
  pages={3281--3295},
  year={2025}
}

@inproceedings{yu2016writinghacker,
  title={Writinghacker: audio based eavesdropping of handwriting via mobile devices},
  author={Yu, Tuo and Jin, Haiming and Nahrstedt, Klara},
  booktitle={Proceedings of the 2016 ACM International Joint Conference on Pervasive and Ubiquitous Computing},
  pages={463--473},
  year={2016}
}

@inproceedings{liu2024tempcompass,
  title={Tempcompass: Do video llms really understand videos?},
  author={Liu, Yuanxin and Li, Shicheng and Liu, Yi and Wang, Yuxiang and Ren, Shuhuai and Li, Lei and Chen, Sishuo and Sun, Xu and Hou, Lu},
  booktitle={Findings of the Association for Computational Linguistics: ACL 2024},
  pages={8731--8772},
  year={2024}
}

@inproceedings{fu2025video,
  title={Video-mme: The first-ever comprehensive evaluation benchmark of multi-modal llms in video analysis},
  author={Fu, Chaoyou and Dai, Yuhan and Luo, Yongdong and Li, Lei and Ren, Shuhuai and Zhang, Renrui and Wang, Zihan and Zhou, Chenyu and Shen, Yunhang and Zhang, Mengdan and others},
  booktitle={2025 IEEE/CVF Conference on Computer Vision and Pattern Recognition (CVPR)},
  pages={24108--24118},
  year={2025},
  organization={IEEE}
}

@article{plamondon2000online,
  title={Online and off-line handwriting recognition: a comprehensive survey},
  author={Plamondon, R{\'e}jean and Srihari, Sargur N},
  journal={IEEE Transactions on pattern analysis and machine intelligence},
  volume={22},
  number={1},
  pages={63--84},
  year={2000},
  publisher={IEEE}
}

@misc{openai2026gpt63,
  author = {{OpenAI}},
  title  = {Introducing {GPT-6.3 Astra}},
  year   = {2026},
  month  = dec,
  url    = {https://openai.com/index/introducing-gpt-6-3-astra/}
}

@misc{deepmind2026gemini4,
  author = {{Google DeepMind}},
  title  = {{Gemini 4 Carbon} Model Card},
  year   = {2026},
  month  = nov,
  url    = {https://deepmind.google/models/model-cards/gemini-4-carbon/}
}

@misc{openai2026gpt62,
  author = {{OpenAI}},
  title  = {Introducing {GPT-6.2 Astra and Sol}},
  year   = {2026},
  month  = nov,
  url    = {https://openai.com/index/introducing-gpt-6-2-astra-sol/}
}

@misc{spacexsi2026grok47,
  author = {{SpaceX Super Intelligence}},
  title  = {Introducing {Grok 4.7}},
  year   = {2026},
  month  = sep,
  url    = {https://spacexsi.com/news/grok-4-7}
}

@article{wu2026motionleak,
  title   = {MotionLeak: Assessing Motion-Based Privacy Leakage in the Age of Multimodal Large Language Models},
  author  = {Wu, Haojie and Cong, Tianshuo},
  journal = {arXiv preprint arXiv:2612.35017},
  year    = {2026},
  url     = {https://arxiv.org/abs/2612.35017}
}

@inproceedings{zhang2025mesh,
  title={Mesh Mamba: A unified state space model for saliency prediction in non-textured and textured meshes},
  author={Zhang, Kaiwei and Zhu, Dandan and Min, Xiongkuo and Zhai, Guangtao},
  booktitle={2025 IEEE/CVF Conference on Computer Vision and Pattern Recognition (CVPR)},
  pages={16219--16228},
  year={2025},
  organization={IEEE}
}

@article{AIBench,
  title   = {AIBench: Towards trustworthy evaluation under the 45° law},
  author  = {Zicheng Zhang and Junying Wang and Yijin Guo and others},
  journal = {Displays},
  year    = {2025},
  pages   = {103255},
  issn    = {0141-9382},
  doi     = {10.1016/j.displa.2025.103255}
}

@article{zhang2025large,
  author    = {Zhang, Zicheng and Wang, Junying and Wen, Farong and Guo, Yijin and others},
  title     = {Large Multimodal Models Evaluation: A Survey},
  journal   = {SCIENCE CHINA Information Sciences},
  year      = {2025},
  number  = {12},
  volume    = {68},
  pages     = {221301-221369},
  doi       = {https://doi.org/10.1007/s11432-025-4676-4}
}

@InProceedings{Gao_2026_CVPR,
    author    = {Gao, Hengjian and Zhang, Kaiwei and Wang, Shibo and Chen, Mingjie and Cao, Qihang and Wang, Xianfeng and Zhu, Yucheng and Min, Xiongkuo and Sun, Wei and Zhu, Dandan and Zhai, Guangtao},
    title     = {LifeEval: A Multimodal Benchmark for Assistive AI in Egocentric Daily Life Tasks},
    booktitle = {Proceedings of the IEEE/CVF Conference on Computer Vision and Pattern Recognition (CVPR)},
    month     = {June},
    year      = {2026},
    pages     = {32892-32902}
}

@article{zhang2025sycophancy,
  title={Sycophancy under pressure: Evaluating and mitigating sycophantic bias via adversarial dialogues in scientific qa},
  author={Zhang, Kaiwei and Jia, Qi and Chen, Zijian and Sun, Wei and Zhu, Xiangyang and Li, Chunyi and Zhu, Dandan and Zhai, Guangtao},
  journal={arXiv preprint arXiv:2508.13743},
  year={2025}
}

@article{yang2026trapped,
  title={Trapped in Your Story: Evaluating Narrative-Induced Sycophancy in Large Language Models},
  author={Yang, Runtai and Zhu, Dandan and Zhang, Kaiwei and Zhai, Guangtao},
  journal={arXiv preprint arXiv:2610.23525},
  year={2026}
}
\endgroup
\end{document}